\RequirePackage{fix-cm}
\documentclass[10pt,twocolumn,letterpaper]{article}
\usepackage[pagenumbers]{cvpr}
\ifdefined\pdfminorversion\pdfminorversion=7\fi
\usepackage{graphicx}
\usepackage{cuted}
\usepackage{amsmath,amssymb}
\usepackage{booktabs,multirow}
\usepackage{array}
\usepackage{xcolor}
\usepackage{colortbl}
\definecolor{cvprblue}{rgb}{0.21,0.49,0.74}
\definecolor{arrblue}{HTML}{245A81}
\definecolor{arrorange}{HTML}{C56A28}
\usepackage[pagebackref,breaklinks,colorlinks,allcolors=cvprblue]{hyperref}
\usepackage[capitalize]{cleveref}
\makeatletter
\renewcommand{\LenToUnit}[1]{\strip@pt\dimexpr#1\relax}
\makeatother

\usepackage{placeins}

\title{TransLayers: Video Layered Depth Recovery in Transparent Scenes}
\author{
Jiyuan Hu\textsuperscript{1}\qquad
Mingwei Li\textsuperscript{1,2}\qquad
Zongxin Yang\textsuperscript{1}\qquad
Yi Yang\textsuperscript{1}\\
\textsuperscript{1}College of Artificial Intelligence, Zhejiang University\qquad
\textsuperscript{2}Zhongguancun Academy\\[4pt]
Project Page: 
\href{https://little612pea.github.io/TransLayers}
{https://little612pea.github.io/TransLayers}
}

\hypersetup{
    pdftitle={TransLayers: Video Layered Depth Recovery in Transparent Scenes},
    pdfauthor={Jiyuan Hu, Mingwei Li, Zongxin Yang, Yi Yang}
}
\begin{document}
\maketitle
\begin{strip}
\centering
\includegraphics[width=.89\linewidth]{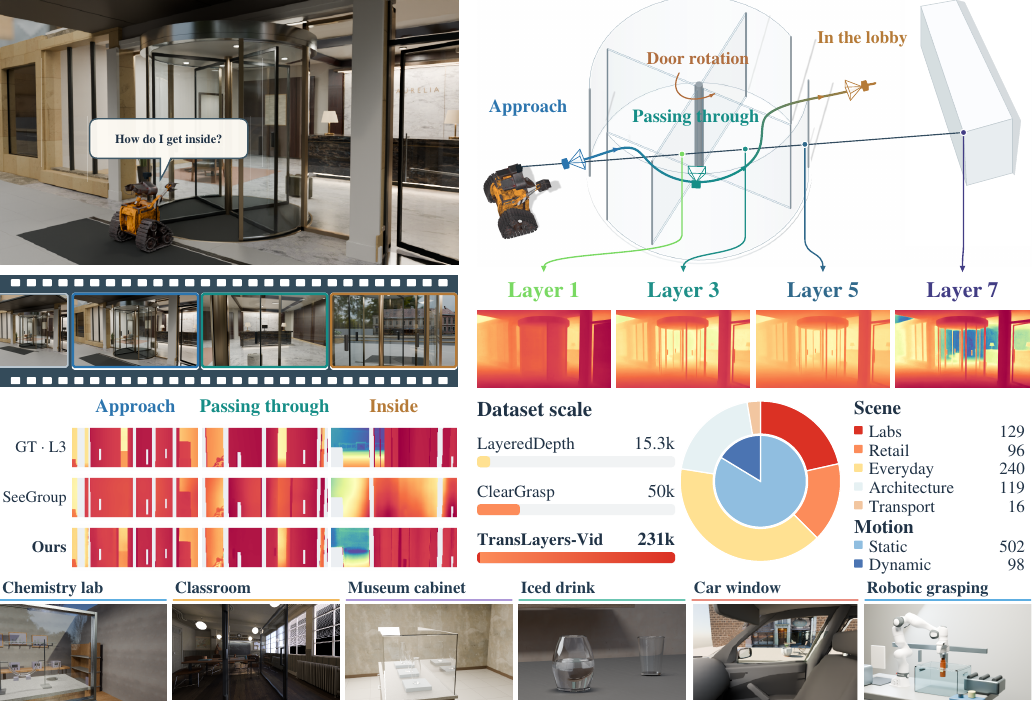}
\captionsetup{hypcap=false}
\captionof{figure}{\textbf{Seeing the glass and the scene beyond it.} A robot traverses a revolving glass door in three successive stages: \textbf{\emph{Approach}}, \textbf{\emph{Passing through}}, and \textbf{\emph{In the lobby}}, shown by the image sequence and camera trajectory. The upper-right schematic illustrates four ray-ordered surface intersections and their recovered depth maps. The lower-left panel compares ground-truth and predicted depths of structures behind the glass across these stages. TransLayers-Vid statistics, scene and motion composition, and dataset examples appear below.}
\captionsetup{hypcap=true}
\label{fig:teaser}%
\end{strip}
\begin{abstract}
Transparent-scene geometry requires recovering both transparent interfaces and the structures behind them. Image-based multilayer depth estimation leaves deeper geometry ambiguous and predictions unstable as viewpoints change. We define \textbf{Video Layered Depth Recovery} to jointly predict the depth and existence of successive surface intersections throughout a video. We introduce \textbf{TransLayers-Vid}, to our knowledge the first transparent-scene video dataset with synchronized multilayer geometry, intersection validity, and camera motion, constructed through an agentic generate--inspect--repair loop. We present \textbf{TransLayers}, a video diffusion framework whose shared-to-specific prediction backbone reuses common scene features while distinguishing transparent interfaces and the geometry behind them. Its memory reuses reliable historical features to guide deeper-surface prediction, given that a surface seen in a nearer layer can appear in a deeper layer with viewpoint changes. On complete video trajectories, TransLayers reduces REL and RMSE by \textbf{48.7\%} and \textbf{36.7\%} over SeeGroup. Across eight benchmark settings, its first-surface REL and RMSE are on average \textbf{55.3\%} and \textbf{47.4\%} lower than Depth Anything 3, demonstrating state-of-the-art multilayer accuracy and broad first-surface generalization.
Code and datasets will be made publicly available.
\end{abstract}

\section{Introduction}\label{sec:intro}
Transparent objects and surfaces are common in everyday environments. Predicting their depth accurately is essential for robotic navigation, scene reconstruction, and precise object manipulation. Understanding these environments requires recovering the geometry of both \textbf{transparent interfaces and the structures visible through them}. For a moving observer, this understanding must also account for changes in viewpoint and visibility. Transparent-scene geometry estimation therefore calls for a representation of the scene's spatial structure that can be interpreted coherently across observations.

Existing methods address complementary aspects of this problem.\textbf{ Image-based multilayer depth estimation} moves beyond a single depth value per pixel to represent several surfaces along a viewing ray. LayeredDepth~\citep{wen2025layereddepth} provides real and synthetic supervision for this setting, while SeeGroup~\citep{wen2026seegroup} further improves multilayer prediction through self-determined surface grouping. In parallel, \textbf{video depth estimation methods} such as DepthCrafter, Video Depth Anything, and DVD~\citep{hu2025depthcrafter,chen2025vda,zhang2026dvd} exploit temporal context to improve depth continuity; DKT~\citep{xu2025dkt} further adapts video diffusion priors to transparent-object depth and normal estimation. These advances support the recovery of multiple surfaces from individual images and temporally coherent single-depth predictions from videos, respectively.

However, recovering multilayer geometry over a video sequence remains challenging for two reasons. First, \textbf{framewise predictions are unstable:} individual estimates may appear plausible yet exhibit temporal jitter, especially for ambiguous deeper surfaces, and produce an incoherent interpretation across the sequence. Second, \textbf{surface ordering is viewpoint-dependent:} as viewpoints change, the same physical surface may appear at a different layer, and the set of visible surfaces may change. The central challenge is therefore to recover ordered multilayer geometry while maintaining a consistent scene interpretation across the sequence as viewpoints change.

Resolving these ambiguities requires \textbf{combining complementary evidence across different frames in the sequence.} A surface that is difficult to resolve behind transparent interfaces in one view may be observed more clearly in another, while temporal context can stabilize predictions across frames. Motivated by this insight, we introduce \textbf{Video Layered Depth Recovery}, the task of jointly predicting the depths and existence of ordered surface intersections throughout a monocular video, leveraging temporal information to improve multilayer accuracy and geometric consistency.

To support this task, we construct \textbf{TransLayers-Vid}, a synthetic dataset providing RGB videos, four-layer depth, and surface-event validity annotations along synchronized camera trajectories, addressing the difficulty of obtaining such supervision with real-world sensors. We develop \textbf{TransLayers}, a unified framework for video layered depth recovery. Its \textbf{Shared-to-Specific Diffusion Transformer (S2S-DiT)} shares scene representations across layers while specializing predictions for individual surfaces, combining common scene context with distinct depth hypotheses. Surface-event prediction and ordered depth composition produce multilayer outputs with explicit surface validity and depth ordering. \textbf{Cross-View Layer Memory (CVLM)} further retains reliable shallow-surface information from historical views to inform deeper-surface prediction, using complementary observations in the video.

On complete transparent-scene videos, TransLayers reduces mean absolute relative error (REL) and root mean squared error (RMSE) by \textbf{48.7\%} and \textbf{36.7\%} over SeeGroup, respectively, with improved temporal consistency. Beyond multilayer recovery, the framework also estimates first-surface depth well: across the eight benchmark settings in \cref{tab:l1-cross-datasets,tab:l1-general-datasets}, first-surface REL and RMSE are on average \textbf{55.3\%} and \textbf{47.4\%} lower than Depth Anything 3, respectively. These results demonstrate improved video multilayer depth recovery alongside broad applicability to first-surface depth estimation.
Our contributions are:
\begin{enumerate}
\item To our knowledge, we are the first to formulate \textbf{Video Layered Depth Recovery}, the task of jointly estimating the depths and existence of ordered surface intersections throughout a monocular video.
\item We introduce \textbf{TransLayers-Vid}, to our knowledge the first transparent-scene video dataset to jointly provide dense ray-ordered multilayer geometry, event validity annotations, and synchronized camera trajectories, constructed via an agentic generate--inspect--repair process.
\item We introduce \textbf{TransLayers}, built on \textbf{S2S-DiT}, which shares scene representations across layers while specializing predictions for individual surfaces, achieving improved multilayer accuracy and temporal consistency alongside strong first-surface generalization.
\end{enumerate}

\section{Related Work}

\subsection{Transparent and Multilayer Geometry}
Transparent perception spans segmentation~\citep{trans10k}, pose estimation~\citep{keypose,phocal}, depth completion~\citep{sajjan2020cleargrasp,fang2022transcg,seeingglass,zhu2021rgb,sun2024diffusion}, monocular/stereo depth~\citep{depth4tom,zhang2024towards,liu2025multi}, and multi-view reconstruction~\citep{tong2023reneus,sun2024nunerf,qiu2023looking,agrawal2024clear}. LayeredDepth~\citep{wen2025layereddepth} offers multilayer supervision; SeeGroup~\citep{wen2026seegroup} groups surfaces; LayeredFlow~\citep{wen2024layeredflow} models multilayer motion. As ray ranks change across video views, TransLayers recovers ordered surfaces.

\subsection{Image and Video Depth Priors}
Depth estimation spans regression and ordinal/bin-based prediction~\citep{eigen2014depth,lee2019big,fu2018deep,bhat2021adabins}, transferable and metric representations~\citep{midas,ranftl2021vision,yang2024dav1,yang2024dav2,lin2025da3,zoedepth,metric3d,hu2024metric3d,unidepth}, and generative priors~\citep{song2020denoising,rombach2022high}. The latter support dense predictors~\citep{ke2024marigold,geowizard,gui2025depthfm,song2025depthmaster,he2025lotus,he2025lotus2}. Video methods~\citep{chen2025vda,hu2025depthcrafter,ke2025video,xu2025geometrycrafter,yang2024depth,shao2025learning,piccinelli2025video,zhang2026dvd} add temporal context, while DKT~\citep{xu2025dkt} targets transparent geometry. Our layer-conditioned predictor reuses historical shallow evidence for deeper surfaces.

\subsection{Supervision and Scene Generation}
ClearPose~\citep{chen2022clearpose} and Booster~\citep{ramirez2022booster} benchmark transparent or reflective geometry; multilayer video further requires synchronized surface labels and motion. Procedural~\citep{yang2024holodeck,raistrick2024infinigen} and agentic~\citep{pfaff2026scenesmith,xia2026sage} scene generation support environment construction. TransLayers-Vid links scene editing with visual, ray-event, and sequence checks to produce synchronized RGB and geometry.

\section{Method}\label{sec:method}
We first formulate video layered depth recovery and describe the construction of synchronized multilayer supervision. We then present the TransLayers framework and its training objectives, showing how layer-specific prediction and historical evidence reuse support transparent-scene geometry recovery (\cref{fig:method-overview}).

\subsection{Video Layered Depth Recovery}
\label{sec:task}\label{sec:layer-conditioned-video}

\suppressfloats[t]
\begin{figure}[t]
\centering
\includegraphics[width=\columnwidth]{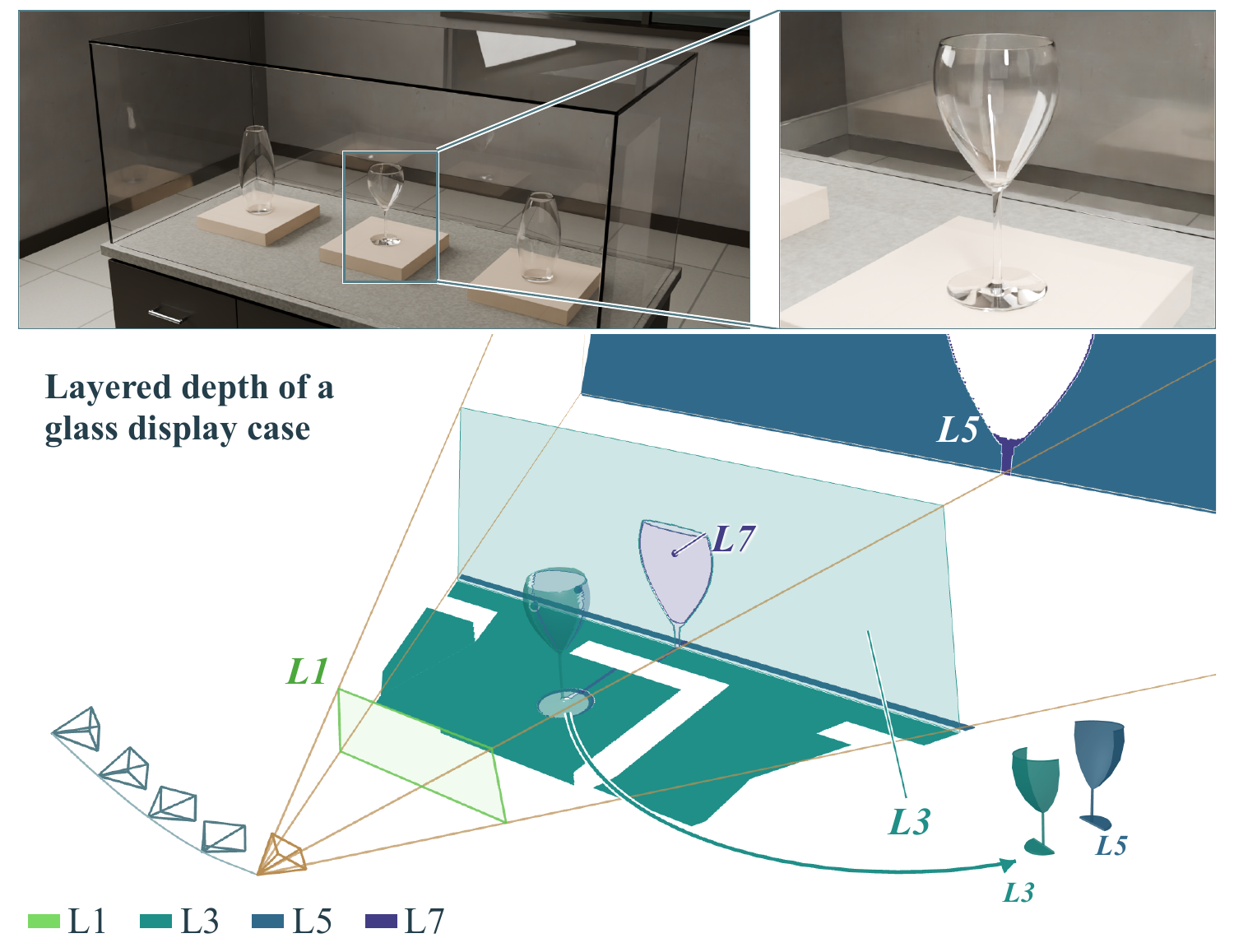}
\caption{\textbf{Layered geometry of a glass display case.} Camera rays pass through the enclosure and the glassware inside. L1/L3/L5/L7 record the depths of the first, third, fifth, and seventh surface intersections encountered from the camera along each ray.}
\label{fig:layer-definition}
\end{figure}

\noindent\textbf{Ray-Ordered Layered Depth.}
Given a monocular RGB video $\mathcal I=(I_1,\ldots,I_T)$, where $I_t\in\mathbb R^{H\times W\times3}$ denotes the frame at time $t$, each pixel $p$ defines a camera ray that intersects transparent interfaces and terminates at the first opaque surface (\cref{fig:layer-definition}). For this ray, let $m=m_t(p)$ denote the number of surface intersections. Their camera-axis depths, from near to far, satisfy $0<d_{t,1}(p)\leq\cdots\leq d_{t,m}(p)$, where $d_{t,k}(p)$ is the depth of intersection $k$. Each layer L$k$ denotes the $k$-th intersection along the current viewing ray. We select $\mathcal K=\{1,3,5,7\}$, skipping nearly coincident exit intersections of thin transparent surfaces. Our task is to predict depth and intersection validity for these layers across the entire video:
\begin{equation}
f_\theta(\mathcal I)=
\big\{(\widehat D_{t,k},\widehat E_{t,k})\big\}_{t=1,\ldots,T;\,k\in\mathcal K}.
\label{eq:video-layered-task}
\end{equation}

\noindent\textbf{Intersection Validity Prediction.}
Since the number of intersections varies across rays, deeper layers may be absent. The ground-truth (GT) validity indicator $E^*_{t,k}(p)=\mathbf{1}[m_t(p)\geq k]$ equals one exactly when the ray reaches intersection $k$. At those pixels its GT depth is $D^*_{t,k}(p)=d_{t,k}(p)$. The first-layer prediction is always valid, $\widehat E_{t,1}(p)\equiv1$. For deeper layers, an event-count head predicts how many of L3, L5, and L7 are present, $\widehat n_t(p)\in\{0,1,2,3\}$, yielding
\begin{equation}
\widehat E_{t,k}(p)
=\mathbf{1}\!\left[\widehat n_t(p)\geq\frac{k-1}{2}\right],
\qquad k\in\{3,5,7\}.
\end{equation}
The resulting masks are nested: $\widehat E_{t,3}\geq\widehat E_{t,5}\geq\widehat E_{t,7}$.

\begin{figure*}[t]
\centering
\includegraphics[width=\textwidth]{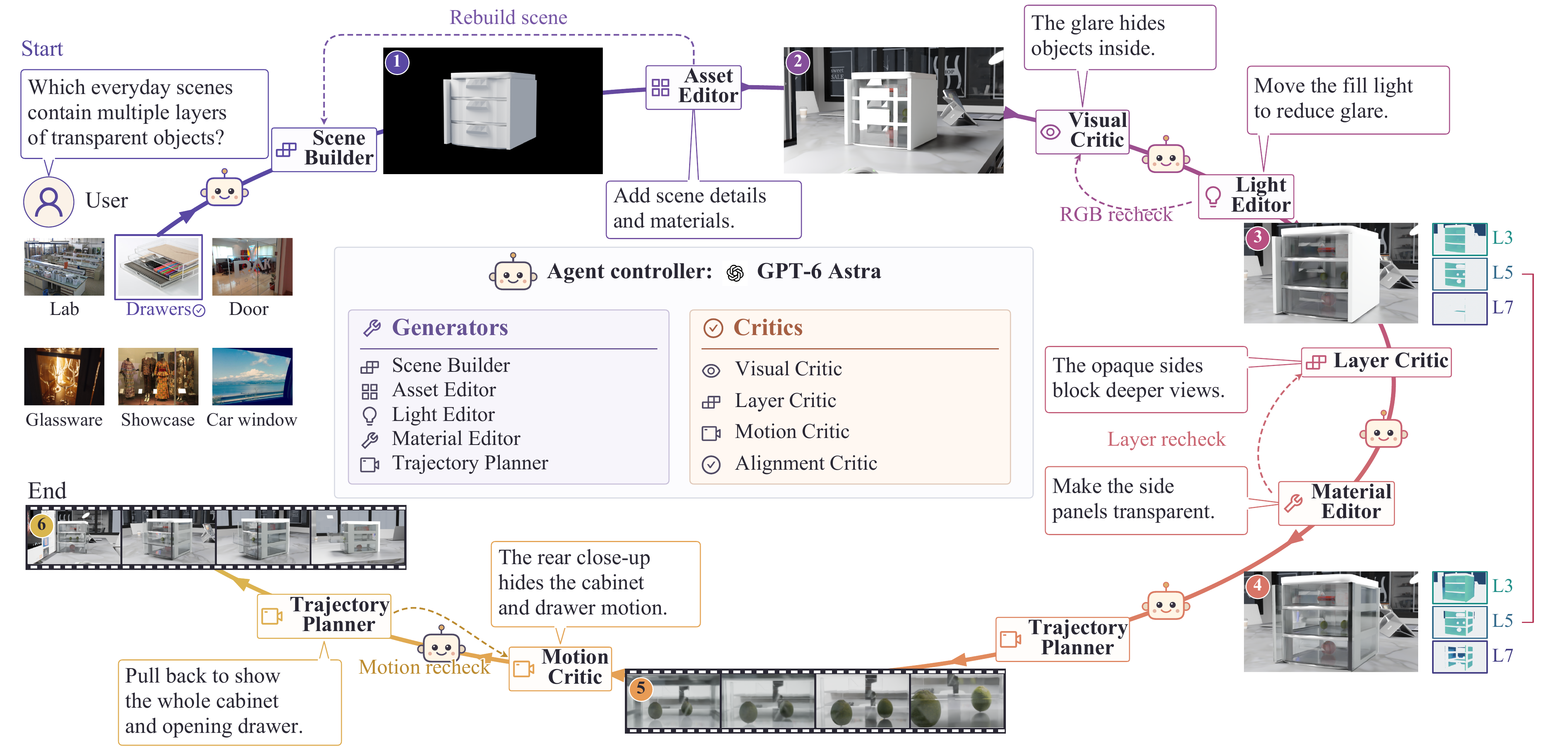}
\caption{\textbf{Agentic construction of TransLayers-Vid.} An agent creates an editable scene program for geometry, appearance, and motion. Visual, ray-event, and motion checks guide targeted repairs, after which affected observations are regenerated and rechecked to ensure consistency across viewpoints. The loop produces synchronized RGB video, layered geometry, and camera trajectories.}

\label{fig:dataset}
\end{figure*}
\subsection{Agentic Dataset Construction}
\label{sec:dataset}
\noindent\textbf{Motivation.}
Transparent surfaces often yield missing or erroneous sensor depth, while hidden surfaces are difficult to annotate consistently across viewpoints. LayeredDepth~\citep{wen2025layereddepth} provides image-level multilayer supervision, and ClearGrasp~\citep{sajjan2020cleargrasp} targets transparent-object depth completion; neither provides videos along smooth camera trajectories with synchronized four-layer depth. We therefore construct TransLayers-Vid in simulation, jointly controlling geometry, appearance, and motion.

\noindent\textbf{Construction pipeline.}
GPT-6 Astra coordinates specialized Blender tools through the feedback loop in \cref{fig:dataset}. During \textbf{scene construction}, the Scene Builder assembles transparent interfaces and contents from real-image references and reusable assets; the Asset Editor refines geometry and placement, returning implausible assemblies for revision. For \textbf{appearance validation}, the Visual Critic checks glare, interface visibility, and readable contents, guiding lighting corrections by the Light Editor. For \textbf{layer validation}, the Layer Critic checks deeper intersections, support, and separation while excluding inherited values; failed checks prompt material corrections by the Material Editor. For \textbf{motion validation}, the Motion Critic checks target retention, collisions, and continuity, and the Trajectory Planner revises camera paths and framing. Each correction is followed by renewed checks. Accepted scenes yield synchronized RGB, depth, event validity, inherited-value masks, and cameras from the same scene revision, followed by reinspection and human-reviewed release.
The dataset spans laboratory, retail, household, architectural, and transport settings, including static scenes and moving-object interactions. It contains \textbf{600 scenes}, each with a \textbf{385-frame sequence}, totaling \textbf{231,000 RGB frames}.

\begin{figure*}[!t]
\centering
\includegraphics[width=\textwidth]{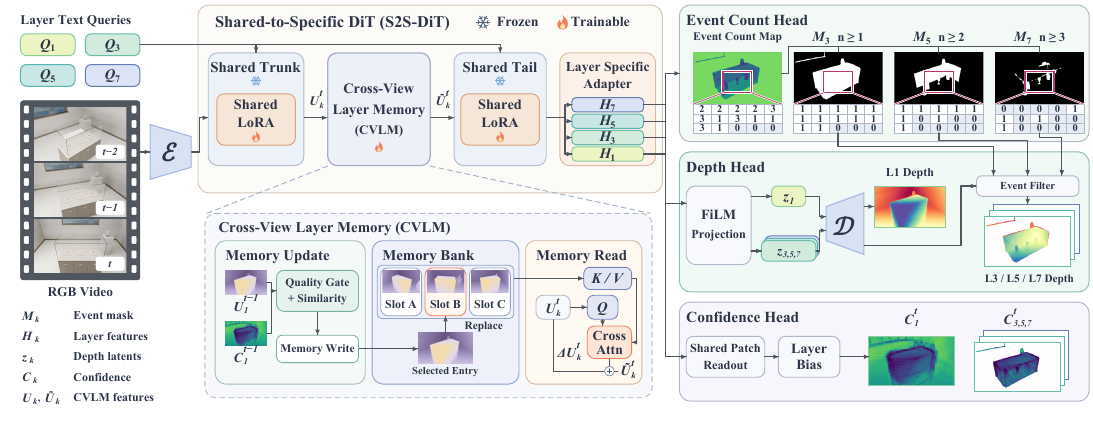}
\caption{\textbf{Overview of TransLayers.} Given an RGB video and layer queries $Q_k$, S2S-DiT predicts depth latents $z_k$, the count $n$ of valid deeper layers, and confidence $C_k$ using shared features and layer-specific adapters. The count defines nested masks $M_k$ for ordered depth composition. CVLM stores historical L1 features and confidence in a bounded bank. For window $t$, deeper-layer features $U_k^t$ at DiT block 20 query the bank through confidence-weighted cross-attention, producing residuals $\Delta U_k^t$ and refined features $\widetilde U_k^t = U_k^t + \Delta U_k^t$.}

\label{fig:method-overview}

\par\medskip
\begin{minipage}[t]{.48\textwidth}
\centering
\includegraphics[width=\columnwidth]{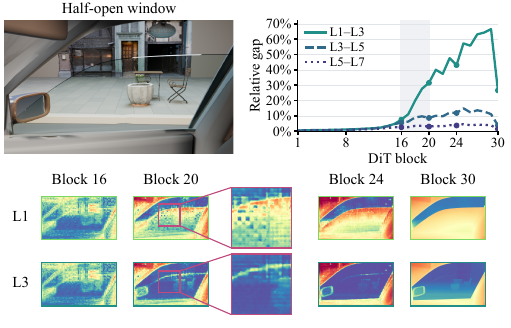}
\caption{\textbf{Layer specialization across DiT blocks.} At a half-open car window, adjacent-layer feature gaps increase in later blocks (top), while L1/L3 inverse-depth readouts reveal distinct surface geometry (bottom). Enlarged block-20 crops highlight differences.}

\label{fig:mlb-feature-evolution}
\end{minipage}\hfill
\begin{minipage}[t]{.48\textwidth}
\centering
\includegraphics[width=\columnwidth]{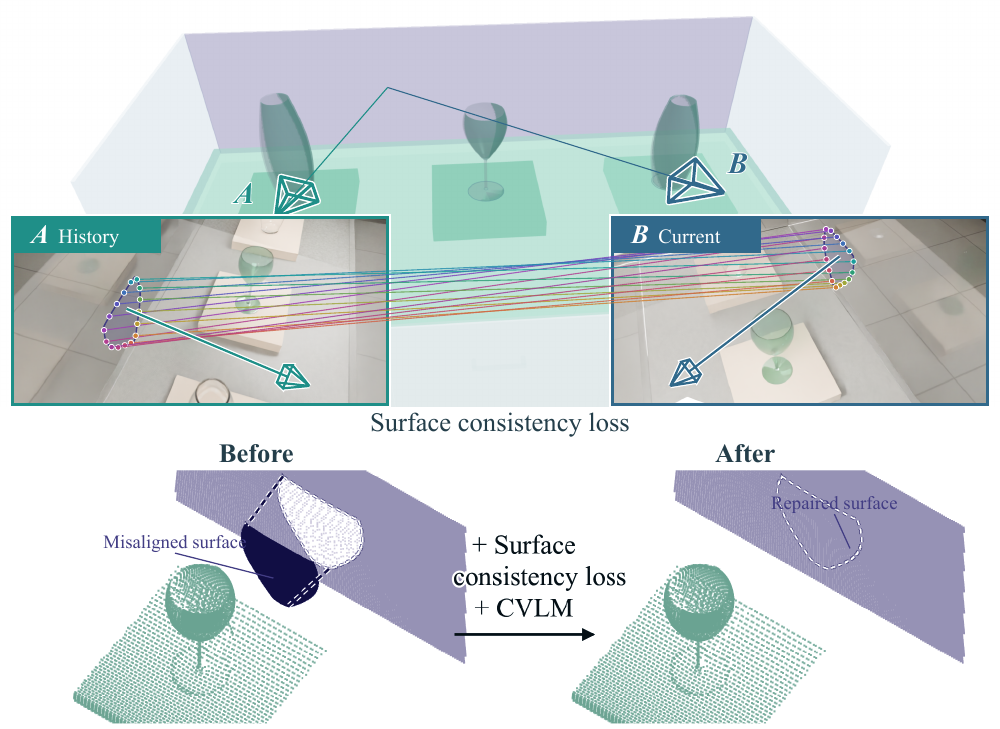}
\caption{\textbf{Cross-view surface consistency.} \textbf{Top:} Colored links identify corresponding surface points across views. \textbf{Bottom:} Schematic point clouds illustrate how SCL and CVLM encourage geometric consistency between observations of the same surface.}

\label{fig:cup-rim-consistency}
\end{minipage}
\end{figure*}

\subsection{TransLayers Framework}
\label{sec:surface-structure}\label{sec:layer-supervision}\label{sec:l1-feature-memory}
\noindent\textbf{Shared-to-Specific DiT and Event Head.} S2S-DiT shares scene context while separating surface hypotheses, and event counting constrains their existence and depth order. The blockwise readouts in \cref{fig:mlb-feature-evolution} show distinct L1/L3 geometry emerging at the glass boundary from the same RGB observation. This motivates sharing scene context in early blocks while reserving late transformations for layer-specific surface hypotheses. We adapt DVD's deterministic video DiT~\citep{peebles2023scalable,zhang2026dvd,wan2025wan}: RGB is encoded once by a variational autoencoder (VAE), and four fixed rank-description embeddings $Q_k$ condition distinct streams. Low-rank adaptation (LoRA)~\citep{hu2022lora} parameters are shared across the first 29 blocks, while the final block uses surface-specific adapters. Base DiT, VAE, and original projection weights are frozen. The depth head maps final surface features $H_k$ to latents $z_k$ through its output readout and the original projection; the frozen VAE decodes $z_k$ into normalized inverse-depth responses $\hat q_k$. For training window $w$, the corresponding targets are
$q^*_{t,k}(p)=\operatorname{clip}((1/D^*_{t,k}(p)-a_w)/(b_w-a_w),0,1)$.
Here $a_w$ and $b_w$ are the first and ninety-ninth percentiles of GT inverse depth, pooled over the window's annotated frames and layers under the cached normalization support. The same bounds apply to all these frames and layers. The normalized targets provide pixel supervision, and their VAE encodings provide latent supervision.

\begin{table*}[t]
\captionsetup{skip=3pt}
\caption{\textbf{Multilayer depth accuracy across image, short-video, and complete-video settings.} SeeGroup and TransLayers are compared on LayeredDepth-Syn, TransLayers-Vid Short (9 frames), and TransLayers-Vid Long (385 frames). Results are reported separately for L1, L3, L5, and L7 using relative error (REL), root mean square error (RMS), and threshold accuracy ($\delta_1$). Lower REL/RMS and higher $\delta_1$ indicate better performance.}
\label{tab:multilayer-three-settings}
\label{tab:layereddepth-multilayer}
\label{tab:layout-static-transfer}
\label{tab:vid9-multilayer}
\label{tab:translayers385-full}
\centering
\begingroup
\setlength{\tabcolsep}{1.7pt}
\renewcommand{\arraystretch}{1.00}
\setlength{\aboverulesep}{1pt}
\setlength{\belowrulesep}{1.5pt}
\setlength{\cmidrulesep}{1pt}
\fontsize{8}{9.3}\selectfont
\begin{tabular}{@{}p{.20\textwidth}p{.15\textwidth}*{12}{>{\raggedleft\arraybackslash}p{\dimexpr(.65\textwidth-26\tabcolsep)/12\relax}}@{}}
\toprule
\multirow{2}{*}{Setting} & \multirow{2}{*}{Method} & \multicolumn{3}{c}{L1} & \multicolumn{3}{c}{L3} & \multicolumn{3}{c}{L5} & \multicolumn{3}{c}{L7}\\
\cmidrule(lr){3-5}\cmidrule(lr){6-8}\cmidrule(lr){9-11}\cmidrule(lr){12-14}
 & & REL$\downarrow$ & RMS$\downarrow$ & $\delta_1\uparrow$ & REL$\downarrow$ & RMS$\downarrow$ & $\delta_1\uparrow$ & REL$\downarrow$ & RMS$\downarrow$ & $\delta_1\uparrow$ & REL$\downarrow$ & RMS$\downarrow$ & $\delta_1\uparrow$\\\midrule
\multirow{2}{*}{\centering LayeredDepth} & SeeGroup~\citep{wen2026seegroup} & \cellcolor{orange!20}9.82 & \cellcolor{orange!20}17.00 & \cellcolor{orange!20}90.67 & \cellcolor{orange!20}10.63 & \cellcolor{orange!20}35.95 & \cellcolor{orange!20}88.37 & \cellcolor{orange!20}10.85 & \cellcolor{orange!20}37.70 & \cellcolor{orange!20}87.72 & \cellcolor{orange!20}13.41 & \cellcolor{orange!20}47.89 & \cellcolor{orange!20}85.60\\
 & \textbf{TransLayers (Ours)} & \cellcolor{red!18}\textbf{9.51} & \cellcolor{red!18}\textbf{14.94} & \cellcolor{red!18}\textbf{90.96} & \cellcolor{red!18}\textbf{10.38} & \cellcolor{red!18}\textbf{35.14} & \cellcolor{red!18}\textbf{88.80} & \cellcolor{red!18}\textbf{10.05} & \cellcolor{red!18}\textbf{37.10} & \cellcolor{red!18}\textbf{88.71} & \cellcolor{red!18}\textbf{12.48} & \cellcolor{red!18}\textbf{46.98} & \cellcolor{red!18}\textbf{85.77}\\
\midrule
\multirow{2}{*}{TransLayers-Vid Short} & SeeGroup~\citep{wen2026seegroup}  & \cellcolor{orange!20}10.36 & \cellcolor{orange!20}32.34 & \cellcolor{orange!20}90.45 & \cellcolor{orange!20}22.44 & \cellcolor{orange!20}81.90 & \cellcolor{orange!20}74.97 & \cellcolor{orange!20}21.87 & \cellcolor{orange!20}83.29 & \cellcolor{orange!20}72.87 & \cellcolor{orange!20}47.41 & \cellcolor{orange!20}124.24 & \cellcolor{orange!20}51.38\\
 & \textbf{TransLayers (Ours)} & \cellcolor{red!18}\textbf{5.94} & \cellcolor{red!18}\textbf{20.75} & \cellcolor{red!18}\textbf{95.50} & \cellcolor{red!18}\textbf{11.71} & \cellcolor{red!18}\textbf{53.77} & \cellcolor{red!18}\textbf{91.25} & \cellcolor{red!18}\textbf{9.09} & \cellcolor{red!18}\textbf{52.84} & \cellcolor{red!18}\textbf{90.69} & \cellcolor{red!18}\textbf{15.56} & \cellcolor{red!18}\textbf{68.57} & \cellcolor{red!18}\textbf{82.51}\\
\midrule
\multirow{2}{*}{TransLayers-Vid Long}  & SeeGroup~\citep{wen2026seegroup} & \cellcolor{orange!20}18.98 & \cellcolor{orange!20}50.96 & \cellcolor{orange!20}75.70 & \cellcolor{orange!20}30.15 & \cellcolor{orange!20}88.64 & \cellcolor{orange!20}60.40 & \cellcolor{orange!20}31.22 & \cellcolor{orange!20}96.92 & \cellcolor{orange!20}66.34 & \cellcolor{orange!20}62.02 & \cellcolor{orange!20}157.30 & \cellcolor{orange!20}41.16\\
  & \textbf{TransLayers (Ours)} & \cellcolor{red!18}\textbf{13.34} & \cellcolor{red!18}\textbf{34.29} & \cellcolor{red!18}\textbf{86.45} & \cellcolor{red!18}\textbf{17.97} & \cellcolor{red!18}\textbf{58.80} & \cellcolor{red!18}\textbf{78.94} & \cellcolor{red!18}\textbf{18.65} & \cellcolor{red!18}\textbf{59.86} & \cellcolor{red!18}\textbf{83.66} & \cellcolor{red!18}\textbf{23.05} & \cellcolor{red!18}\textbf{96.21} & \cellcolor{red!18}\textbf{71.97}\\
\bottomrule
\end{tabular}
\endgroup

\end{table*}

\begin{table*}[t]
\captionsetup{skip=3pt}
\caption{\textbf{First-layer depth accuracy on transparent-scene benchmarks.} Image- and video-based methods are evaluated on LayeredDepth-Syn~\citep{wen2025layereddepth}, TransLayers-Vid Short and Long, and SafeLab~\citep{bai2026safelab} using REL, RMS, and $\delta_1$.}
\label{tab:l1-cross-datasets}
\label{tab:compact-generalization}
\centering
\begingroup
\setlength{\tabcolsep}{2.4pt}
\renewcommand{\arraystretch}{0.86}
\setlength{\aboverulesep}{1pt}
\setlength{\belowrulesep}{1.5pt}
\setlength{\cmidrulesep}{1pt}
\fontsize{8.5}{10.0}\selectfont
\begin{tabular}{@{}p{\dimexpr.150\textwidth-2\tabcolsep\relax}p{.085\textwidth}*{12}{>{\raggedleft\arraybackslash}p{\dimexpr(.765\textwidth-24\tabcolsep)/12\relax}}@{}}
\toprule
\multirow{2}{*}{Method} & \multirow{2}{*}{Venue} & \multicolumn{3}{c}{LayeredDepth} & \multicolumn{3}{c}{TransLayers-Vid Short} & \multicolumn{3}{c}{TransLayers-Vid Long} & \multicolumn{3}{c}{SafeLab}\\
\cmidrule(lr){3-5}\cmidrule(lr){6-8}\cmidrule(lr){9-11}\cmidrule(lr){12-14}
 & & REL$\downarrow$ & RMS$\downarrow$ & $\delta_1\uparrow$ & REL$\downarrow$ & RMS$\downarrow$ & $\delta_1\uparrow$ & REL$\downarrow$ & RMS$\downarrow$ & $\delta_1\uparrow$ & REL$\downarrow$ & RMS$\downarrow$ & $\delta_1\uparrow$\\\midrule
\rowcolor{gray!15}\multicolumn{14}{@{}l@{}}{\textit{Image-based methods}}\\
DA2\hfill\citep{yang2024dav2} & NeurIPS~24' & 17.39 & 28.30 & 80.63 & 14.90 & 42.68 & 86.62 & 28.15 & 71.80 & 62.71 & 19.63 & 30.87 & 72.86\\
Marigold\hfill\citep{ke2024marigold} & CVPR~24' & 16.51 & 27.56 & 81.25 & 10.01 & 30.51 & 94.07 & 21.11 & 58.27 & 72.75 & 34.89 & 33.54 & 73.67\\
Lotus\hfill\citep{he2025lotus} & ICLR~25' & 15.25 & 25.55 & 82.75 & 10.43 & 32.77 & 93.41 & 22.01 & 60.57 & 71.26 & 23.50 & \cellcolor{yellow!24}20.28 & 80.51\\
MoGe-2\hfill\citep{wang2025moge2} & NeurIPS~25' & 11.91 & 20.13 & \cellcolor{yellow!24}88.05 & 8.60 & 29.30 & 92.18 & \cellcolor{yellow!24}19.42 & \cellcolor{orange!20}48.44 & \cellcolor{orange!20}80.50 & 38.55 & 40.92 & 65.20\\
Lotus-2\hfill\citep{he2025lotus2} & arXiv~25' & \cellcolor{yellow!24}11.57 & \cellcolor{yellow!24}19.39 & 87.98 & \cellcolor{orange!20}7.80 & \cellcolor{orange!20}24.22 & \cellcolor{red!18}\textbf{96.60} & 21.98 & 56.08 & 70.13 & \cellcolor{orange!20}3.87 & \cellcolor{orange!20}13.91 & \cellcolor{orange!20}98.86\\
DA3\hfill\citep{lin2025da3} & ICLR~26' & 16.52 & 26.73 & 82.21 & 9.31 & 34.09 & 92.53 & 22.04 & 61.10 & 72.16 & 60.37 & 52.91 & 73.54\\
SeeGroup\hfill\citep{wen2026seegroup} & CVPR~26' & \cellcolor{orange!20}9.82 & \cellcolor{orange!20}17.00 & \cellcolor{orange!20}90.67 & 10.36 & 32.34 & 90.45 & \cellcolor{orange!20}18.98 & \cellcolor{yellow!24}50.96 & \cellcolor{yellow!24}75.70 & 53.42 & 51.85 & 67.06\\
SeeClear\hfill\citep{wang2026seeclear} & ECCV~26' & 13.65 & 23.09 & 85.77 & 9.04 & 29.65 & 92.12 & 23.79 & 56.47 & 75.22 & 48.64 & 50.14 & 64.76\\
\rowcolor{gray!15}\multicolumn{14}{@{}l@{}}{\textit{Video-based methods}}\\
VDA\hfill\citep{chen2025vda} & CVPR~25' & 18.18 & 29.68 & 79.65 & 13.43 & 40.98 & 89.05 & 23.50 & 62.22 & 71.95 & 22.99 & 31.96 & 77.67\\
FlashDepth\hfill\citep{chou2025flashdepth} & ICCV~25' & 18.22 & 28.30 & 79.70 & 13.24 & 36.66 & 89.81 & 22.62 & 55.16 & 72.82 & 57.18 & 42.99 & 73.50\\
DepthCrafter\hfill\citep{hu2025depthcrafter} & CVPR~25' & 32.20 & 47.22 & 61.39 & 22.18 & 60.25 & 76.08 & 41.98 & 93.30 & 49.93 & 43.96 & 43.58 & 60.91\\
DKT\hfill\citep{xu2025dkt} & arXiv~25' & 30.69 & 43.72 & 64.16 & 21.12 & 50.55 & 81.45 & 28.98 & 66.86 & 63.59 & 33.98 & 35.84 & 68.35\\
DVD\hfill\citep{zhang2026dvd} & arXiv~26' & 15.73 & 23.67 & 83.62 & \cellcolor{yellow!24}8.16 & \cellcolor{yellow!24}25.73 & \cellcolor{yellow!24}94.16 & 26.44 & 63.05 & 68.03 & \cellcolor{yellow!24}14.10 & 20.72 & \cellcolor{yellow!24}84.44\\
ICDepth\hfill\citep{he2026icdepth} & ECCV~26' & 25.83 & 37.12 & 70.52 & 18.36 & 54.76 & 81.65 & 32.23 & 79.56 & 60.35 & 75.36 & 70.04 & 56.42\\
\midrule
\multicolumn{2}{@{}l}{\textbf{TransLayers (Ours)}} & \cellcolor{red!18}\textbf{9.51} & \cellcolor{red!18}\textbf{14.94} & \cellcolor{red!18}\textbf{90.96} & \cellcolor{red!18}\textbf{5.94} & \cellcolor{red!18}\textbf{20.75} & \cellcolor{orange!20}95.50 & \cellcolor{red!18}\textbf{13.34} & \cellcolor{red!18}\textbf{34.29} & \cellcolor{red!18}\textbf{86.45} & \cellcolor{red!18}\textbf{3.29} & \cellcolor{red!18}\textbf{8.46} & \cellcolor{red!18}\textbf{99.72}\\
\bottomrule
\end{tabular}
\endgroup
\end{table*}

\begin{figure*}[!t]\centering
\includegraphics[width=\textwidth]{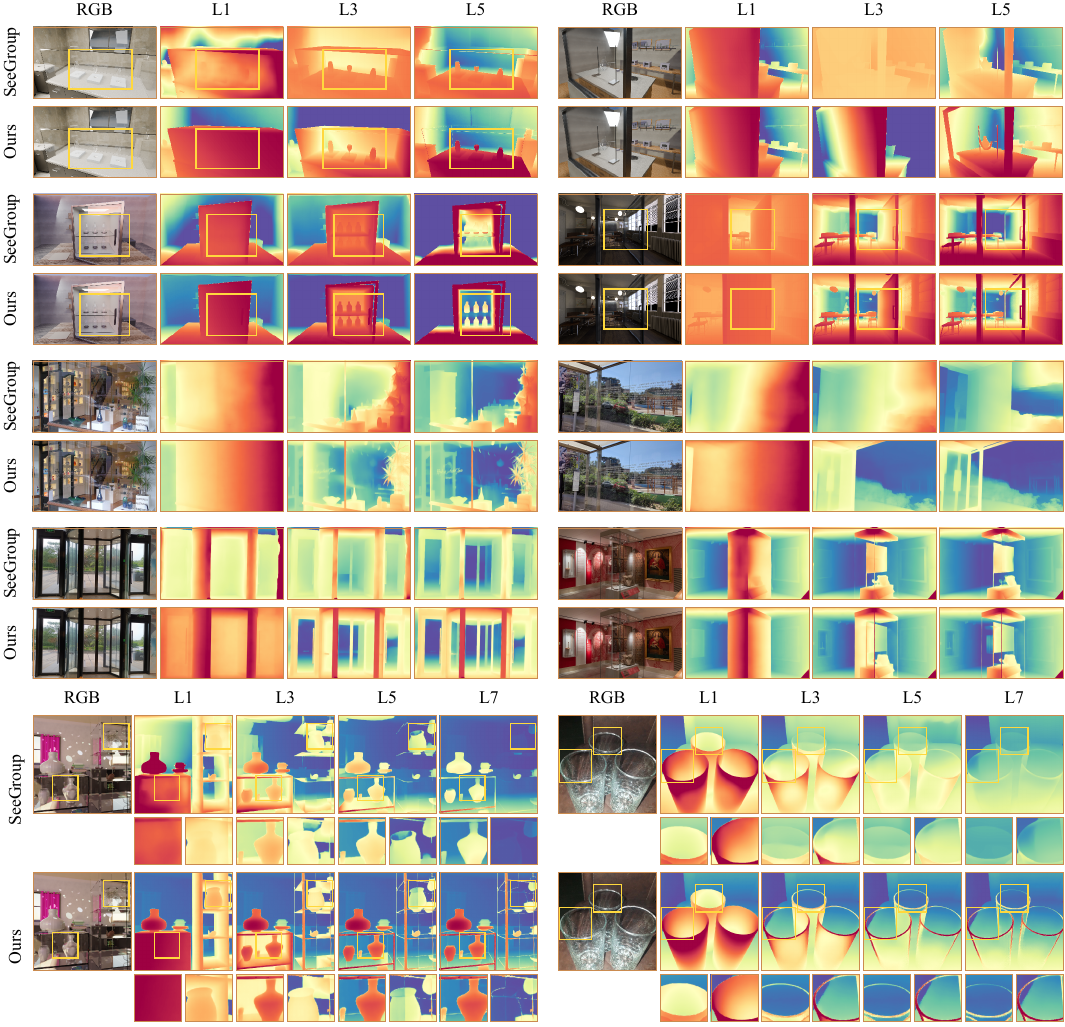}
\caption{\textbf{Multilayer depth comparisons.} Top: TransLayers-Vid and in-the-wild examples (L1/L3/L5). Bottom: one case each from LayeredDepth-Syn (left) and LayeredDepth-Real (right), showing L1/L3/L5/L7 with enlarged details. \raisebox{-0.15ex}{\includegraphics[height=1.4ex]{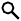}}~Please zoom in for details.}
\label{fig:main-translayers-qualitative}\label{fig:layereddepth-qualitative}\end{figure*}
\begin{table*}[t]
\captionsetup{skip=3pt}
\caption{\textbf{First-layer depth accuracy on general-scene benchmarks.} Comparison with image- and video-based methods on TransPhy3D~\citep{xu2025dkt}, TartanAir~\citep{tartanair}, Bonn~\citep{palazzolo2019iros}, and DREDS~\citep{dai2022domain}, reporting REL, RMS, and $\delta_1$.}
\label{tab:l1-general-datasets}
\centering
\begingroup
\setlength{\tabcolsep}{2.4pt}
\renewcommand{\arraystretch}{0.86}
\setlength{\aboverulesep}{1pt}
\setlength{\belowrulesep}{1.5pt}
\setlength{\cmidrulesep}{1pt}
\fontsize{8.5}{10.0}\selectfont
\begin{tabular}{@{}p{\dimexpr.150\textwidth-2\tabcolsep\relax}p{.085\textwidth}*{12}{>{\raggedleft\arraybackslash}p{\dimexpr(.765\textwidth-24\tabcolsep)/12\relax}}@{}}
\toprule
\multirow{2}{*}{Method} & \multirow{2}{*}{Venue} & \multicolumn{3}{c}{TransPhy3D} & \multicolumn{3}{c}{TartanAir} & \multicolumn{3}{c}{Bonn} & \multicolumn{3}{c}{DREDS}\\
\cmidrule(lr){3-5}\cmidrule(lr){6-8}\cmidrule(lr){9-11}\cmidrule(lr){12-14}
 & & REL$\downarrow$ & RMS$\downarrow$ & $\delta_1\uparrow$ & REL$\downarrow$ & RMS$\downarrow$ & $\delta_1\uparrow$ & REL$\downarrow$ & RMS$\downarrow$ & $\delta_1\uparrow$ & REL$\downarrow$ & RMS$\downarrow$ & $\delta_1\uparrow$\\\midrule
\rowcolor{gray!15}\multicolumn{14}{@{}l@{}}{\textit{Image-based methods}}\\
DA2\hfill\citep{yang2024dav2} & NeurIPS~24' & 34.18 & 77.86 & 57.34 & \cellcolor{yellow!24}9.25 & \cellcolor{yellow!24}27.07 & 91.22 & 8.20 & 23.62 & 94.28 & 2.83 & 2.75 & 99.90\\
Marigold\hfill\citep{ke2024marigold} & CVPR~24' & 33.74 & 94.47 & 60.73 & 11.42 & 32.48 & 87.09 & 5.73 & 19.81 & 97.20 & 4.81 & 4.56 & 98.75\\
Lotus\hfill\citep{he2025lotus} & ICLR~25' & 35.25 & 85.85 & 60.17 & 10.69 & 29.78 & 87.74 & 5.87 & 19.67 & 97.28 & 2.57 & 2.58 & 99.85\\
MoGe-2\hfill\citep{wang2025moge2} & NeurIPS~25' & \cellcolor{yellow!24}23.54 & \cellcolor{orange!20}73.47 & \cellcolor{yellow!24}68.36 & 12.11 & 34.98 & 86.13 & \cellcolor{yellow!24}3.49 & \cellcolor{yellow!24}15.76 & \cellcolor{red!18}\textbf{98.76} & \cellcolor{yellow!24}2.37 & \cellcolor{yellow!24}2.34 & 99.88\\
Lotus-2\hfill\citep{he2025lotus2} & arXiv~25' & 36.42 & 83.93 & 57.19 & \cellcolor{orange!20}7.40 & \cellcolor{orange!20}21.48 & \cellcolor{orange!20}93.97 & 4.40 & 16.85 & \cellcolor{yellow!24}98.33 & \cellcolor{orange!20}2.24 & \cellcolor{orange!20}2.33 & \cellcolor{yellow!24}99.92\\
DA3\hfill\citep{lin2025da3} & ICLR~26' & 28.16 & 85.45 & 62.61 & 14.12 & 38.44 & 81.58 & 4.73 & 18.00 & 97.70 & 4.39 & 4.26 & 99.57\\
SeeGroup\hfill\citep{wen2026seegroup} & CVPR~26' & 50.32 & 114.38 & 46.43 & 14.50 & 40.22 & 82.43 & 6.39 & 21.43 & 97.26 & 3.92 & 3.71 & 99.67\\
SeeClear\hfill\citep{wang2026seeclear} & ECCV~26' & 23.71 & \cellcolor{red!18}\textbf{72.40} & 67.26 & 10.32 & 32.43 & 87.87 & \cellcolor{orange!20}3.48 & \cellcolor{orange!20}15.54 & \cellcolor{red!18}\textbf{98.76} & 2.43 & 2.39 & 99.89\\
\rowcolor{gray!15}\multicolumn{14}{@{}l@{}}{\textit{Video-based methods}}\\
VDA\hfill\citep{chen2025vda} & CVPR~25' & 39.14 & 95.92 & 54.26 & 10.25 & 29.23 & 88.09 & 5.03 & 18.98 & 98.13 & 2.48 & 2.45 & 99.91\\
FlashDepth\hfill\citep{chou2025flashdepth} & ICCV~25' & 54.50 & 154.33 & 48.42 & 10.21 & 28.86 & \cellcolor{yellow!24}91.32 & 5.23 & 19.22 & 98.08 & 3.15 & 3.11 & 99.84\\
DepthCrafter\hfill\citep{hu2025depthcrafter} & CVPR~25' & 43.39 & 294.24 & 34.37 & 21.14 & 48.16 & 71.60 & 6.12 & 21.64 & 98.04 & 6.31 & 5.87 & 98.92\\
DKT\hfill\citep{xu2025dkt} & arXiv~25' & \cellcolor{orange!20}17.46 & 90.73 & \cellcolor{orange!20}83.05 & 38.60 & 79.12 & 51.83 & 15.19 & 39.96 & 82.30 & 2.58 & 2.51 & 99.84\\
DVD\hfill\citep{zhang2026dvd} & arXiv~26' & 57.83 & 127.20 & 56.65 & 10.98 & 28.76 & 89.53 & 6.40 & 20.81 & 96.38 & 3.81 & 3.78 & 99.88\\
ICDepth\hfill\citep{he2026icdepth} & ECCV~26' & 68.60 & 135.24 & 57.00 & 14.95 & 35.95 & 81.93 & 6.67 & 22.43 & 97.21 & 3.43 & 3.34 & \cellcolor{orange!20}99.94\\
\midrule
\multicolumn{2}{@{}l}{\textbf{TransLayers (Ours)}} & \cellcolor{red!18}\textbf{11.04} & \cellcolor{yellow!24}77.53 & \cellcolor{red!18}\textbf{87.35} & \cellcolor{red!18}\textbf{6.42} & \cellcolor{red!18}\textbf{18.64} & \cellcolor{red!18}\textbf{95.03} & \cellcolor{red!18}\textbf{2.96} & \cellcolor{red!18}\textbf{12.12} & \cellcolor{orange!20}98.65 & \cellcolor{red!18}\textbf{1.00} & \cellcolor{red!18}\textbf{1.09} & \cellcolor{red!18}\textbf{99.99}\\
\bottomrule
\end{tabular}
\endgroup
\end{table*}

The event-count head predicts the number of valid queried deeper intersections, $n\in\{0,1,2,3\}$, from concatenated deep-layer features. The resulting masks $M_k=\widehat E_k$ guide composition of $\hat q_k$ into $\bar q_k$, with $k^-$ denoting the preceding retained rank:
\begin{equation}
\begin{gathered}
M_k=\mathbf1[n\geq(k-1)/2],\qquad \bar q_1=\hat q_1,\\
\bar q_k=
\begin{cases}
\min(\hat q_k,\bar q_{k^-}),&M_k=1,\\
\bar q_{k^-},&M_k=0,
\end{cases}
\quad k\in\{3,5,7\}.
\end{gathered}
\label{eq:event-readout}
\end{equation}
The event filter in \cref{fig:method-overview} implements this mask-guided composition. At each pixel, a predicted absent intersection inherits the preceding composed depth; a present intersection uses the candidate constrained by the preceding surface. The first-surface response is retained unchanged.

\noindent\textbf{Cross-view layer memory.} Nearer surfaces are generally predicted more accurately and receive higher confidence in our model. CVLM retrieves snapshots from previously completed windows. Each snapshot stores endpoint first-surface features and their associated confidence. The confidence head maps final features to a reliability score $C_k=\sigma(g_\theta(H_k))\in(0,1)$, where $g_\theta$ is the confidence readout and $\sigma$ the sigmoid function. It is supervised by detached depth prediction errors.
The three-slot bank excludes invalid feature vectors and snapshots with insufficient valid support, summarizing each snapshot by confidence-weighted feature pooling. A fixed maintenance policy ranks snapshots by mean reliability, feature dissimilarity from stored snapshots, and recency. When full, the bank discards the lowest-priority existing or incoming snapshot. Each window reads the bank before writing its endpoint snapshot.

To use the stored surface evidence, current deeper-surface features $U_k^t$ query the memory bank through cross-attention, with historical first-surface features providing keys and values. The retained feature--confidence pairs are $\mathcal M=\{(U_1^\tau,C_1^\tau)\}_{\tau<t}$. Here, $t$ and $\tau$ index window processing order; $\tau<t$ denotes a previously completed source window. Confidence-weighted cross-attention updates the current features as
\begin{equation}
\begin{gathered}
\widetilde U_k^t=U_k^t+\Delta U_k^t,\\
\Delta U_k^t=\mathcal R_\theta\!\left(U_k^t,
\operatorname{Attn}_{C}(U_k^t,\mathcal M)\right).
\end{gathered}
\label{eq:cvlm-attn}
\end{equation}
Here $\operatorname{Attn}_{C}$ weights historical keys by confidence, and $\mathcal R_\theta$ gates and projects the retrieved message using the current query. The reader is inserted at DiT block 20 and updates only deeper-surface features.

\noindent\textbf{Training objectives.} We optimize reconstruction, surface geometry, and event--reliability objectives jointly:
\begin{equation}
\mathcal L=\lambda_{\mathrm{pix}}\mathcal L_{\mathrm{pix}}+\lambda_{\mathrm{lat}}\mathcal L_{\mathrm{lat}}+\mathcal L_{\mathrm{geo}}+\mathcal L_{\mathrm{aux}}.
\label{eq:total-loss}
\end{equation}
The $\lambda$ coefficients balance the individual losses.
Reconstruction combines pixelwise absolute error ($\mathcal L_{\mathrm{pix}}$, $\ell_1$) and latent mean squared error ($\mathcal L_{\mathrm{lat}}$, MSE). Both terms supervise every annotated layer, using GT-valid pixels for $\mathcal L_{\mathrm{pix}}$ and cached valid-latent support for $\mathcal L_{\mathrm{lat}}$; single-layer data supervise only the frontmost layer.
Geometry combines interval accuracy, depth ordering, and cross-view surface consistency: $\mathcal L_{\mathrm{geo}}=\lambda_{\mathrm{gap}}\mathcal L_{\mathrm{gap}}+\lambda_{\mathrm{ord}}\mathcal L_{\mathrm{ord}}+\lambda_{\mathrm{SCL}}\mathcal L_{\mathrm{SCL}}$. Here $\mathcal L_{\mathrm{gap}}$ groups adjacent-surface interval errors over the supervised readouts. For the set $\mathcal E$ of verified cross-view pairs of the same physical surface point, let $e_i=\hat X_i-X_i^*=r_i(\hat Z_i-Z_i^*)$ denote the error between predicted and GT world points, where $r_i$ is the world-space camera ray per unit camera-$Z$. The surface consistency loss (SCL) is
\begin{equation}
\mathcal L_{\mathrm{SCL}}=
\sum_{(i,j)\in\mathcal E}\sum_{c=1}^{3}
\operatorname{SmoothL1}(e_{i,c}-e_{j,c})/(3|\mathcal E|).
\label{eq:physical-3d-main}
\end{equation}
This loss couples observations of the same surface across viewpoints and ray ranks while preserving their ground-truth displacement (\cref{fig:cup-rim-consistency}).
Auxiliary supervision is $\mathcal L_{\mathrm{aux}}=\lambda_{\mathrm{count}}\mathcal L_{\mathrm{count}}+\lambda_{\mathrm{conf}}\mathcal L_{\mathrm{conf}}$. Count uses balanced cross-entropy and allowed-class likelihood for partial labels; confidence is supervised by detached depth errors over GT-valid layers. See the supplement for details.

\section{Experiments}\label{sec:experiments}

\subsection{Experimental Setup}\label{sec:implementation}\label{sec:long-video-inference}\label{sec:metrics}
\noindent\textbf{Benchmarks and baselines.} We compare multilayer depth with SeeGroup~\citep{wen2026seegroup} on LayeredDepth-Syn and 50 TransLayers-Vid scenes (Short: 9 frames; Long: 385 frames). First-layer tests cover SafeLab, TransPhy3D, TartanAir~\citep{tartanair}, Bonn, and DREDS~\citep{dai2022domain}, using the image and video baselines in \cref{tab:l1-cross-datasets,tab:l1-general-datasets}.

\noindent\textbf{Inference and evaluation.} We process Short jointly and Long in bidirectional 45-frame windows at stride 9, using prediction-only affine alignment and linear blending. Video evaluation uses one GT-assisted calibration per video, shared across frames and layers. For depth, REL measures relative error, RMSE absolute error magnitude, and $\delta_1$ accuracy within a 1.25 ratio threshold~\citep{eigen2014depth}. Count accuracy measures event-count correctness; validity-mask IoU measures overlap with GT~\citep{trans10k}. See the supplement for details.

\subsection{Quantitative Results}\label{sec:temporal-consistency}
\noindent\textbf{Multilayer depth accuracy.} Gains extend beyond the nearest interface to geometry seen through several transparent surfaces (\cref{tab:multilayer-three-settings}). They are larger on video than on single images, consistent with the value of complementary views.

\begin{table}[t]
\captionsetup{skip=3pt}
\caption{\textbf{Temporal depth-change errors} averaged over all layers.}
\label{tab:temporal-consistency}
\centering
\begingroup\fontsize{7.5}{8.8}\selectfont\setlength{\tabcolsep}{3pt}
\renewcommand{\arraystretch}{1.00}
\setlength{\aboverulesep}{1pt}
\setlength{\belowrulesep}{1.5pt}
\setlength{\cmidrulesep}{1pt}
\begin{tabular*}{\linewidth}{@{\extracolsep{\fill}}lrr@{}}
\toprule
Method & DTCE (m)$\downarrow$ & TGSE (m$^2$)$\downarrow$\\
\midrule
SeeGroup~\citep{wen2026seegroup} & \cellcolor{orange!20}0.1202 & \cellcolor{orange!20}0.2127\\
\textbf{TransLayers (Ours)} & \cellcolor{red!18}\textbf{0.0781} & \cellcolor{red!18}\textbf{0.1712}\\
\bottomrule
\end{tabular*}\endgroup

\end{table}

\noindent\textbf{Temporal depth evolution.} Following DRENDS~\citep{loza2026drends} and VDPP~\citep{yoon2026vdpp}, we report Depth Temporal Consistency Error (DTCE) and Temporal Gradient Squared Error (TGSE) averaged over all layers (\cref{tab:temporal-consistency}). TransLayers achieves better temporal consistency than SeeGroup.

\noindent\textbf{First-layer generalization.} Recovering deeper geometry retains competitive first-layer accuracy across transparent and general scenes (\cref{tab:l1-cross-datasets,tab:l1-general-datasets}).

\subsection{Qualitative Results}
Across glassware, display cabinets, and glazed interiors, TransLayers more clearly separates transparent boundaries from transmitted background structures than SeeGroup (\cref{fig:main-translayers-qualitative}). It preserves finer contours and produces fewer spurious surfaces in image and real-object examples (\cref{fig:layereddepth-qualitative}). In-the-wild photographs further show clearer glass interfaces and deeper structures, illustrating transfer from synthetic training scenes to real imagery.

\subsection{Ablation Studies}
\begin{table}[t]
\captionsetup{skip=3pt}
\caption{\textbf{Ablation on} (a) depth objectives, (b) query and adapter design, and (c) event supervision.}
\label{tab:ablation}
\label{tab:ablation-loss}
\label{tab:ablation-routing}
\label{tab:ablation-event}
\centering
\begingroup
\fontsize{8}{9.3}\selectfont
\setlength{\tabcolsep}{2pt}
\renewcommand{\arraystretch}{1.00}
\setlength{\aboverulesep}{1pt}
\setlength{\belowrulesep}{1.5pt}
\setlength{\cmidrulesep}{1pt}
\par\vspace{2pt}
{\fontsize{8}{9.3}\selectfont (a) Training objectives\par}\vspace{0.5pt}
\begin{tabular*}{\linewidth}{@{\extracolsep{\fill}}lrr@{}}
\toprule
Configuration & REL (\%)$\downarrow$ & RMSE (cm)$\downarrow$\\
\midrule
Depth latent MSE only & \cellcolor{yellow!24}5.1898 & \cellcolor{orange!20}32.11\\
+ Pixel $\ell_1$ & \cellcolor{orange!20}5.1455 & \cellcolor{yellow!24}32.20\\
+ Pixel $\ell_1$ + SCL (ours) & \cellcolor{red!18}\textbf{5.0819} & \cellcolor{red!18}\textbf{31.65}\\
\bottomrule
\end{tabular*}
\par\vspace{2pt}
{\fontsize{8}{9.3}\selectfont (b) Query and adapter controls\par}\vspace{0.5pt}
\begin{tabular*}{\linewidth}{@{\extracolsep{\fill}}lrr@{}}
\toprule
Configuration & REL (\%)$\downarrow$ & RMSE (cm)$\downarrow$\\
\midrule
Single query & 10.6189 & 49.62\\
Four queries, shared LoRA & \cellcolor{yellow!24}5.2815 & \cellcolor{orange!20}32.60\\
Four queries, independent LoRA & \cellcolor{orange!20}5.2584 & \cellcolor{yellow!24}32.61\\
Four queries, S2S-DiT (ours) & \cellcolor{red!18}\textbf{5.0819} & \cellcolor{red!18}\textbf{31.65}\\
\bottomrule
\end{tabular*}
\par\vspace{2pt}
{\fontsize{8}{9.3}\selectfont (c) Event supervision (all values in \%)\par}\vspace{0.5pt}
\begin{tabular*}{\linewidth}{@{\extracolsep{\fill}}lrrrr@{}}
\toprule
Supervision & Count acc.$\uparrow$ & M3 IoU$\uparrow$ & M5 IoU$\uparrow$ & M7 IoU$\uparrow$\\
\midrule
Off & 46.30 & 8.04 & 3.74 & 0.59\\
Count & \cellcolor{orange!20}92.52 & \cellcolor{orange!20}63.11 & \cellcolor{orange!20}56.17 & \cellcolor{orange!20}28.23\\
Count + SCL (ours) & \cellcolor{red!18}\textbf{93.75} & \cellcolor{red!18}\textbf{68.60} & \cellcolor{red!18}\textbf{59.14} & \cellcolor{red!18}\textbf{32.08}\\
\bottomrule
\end{tabular*}
\endgroup

\end{table}

We evaluate the complete set of ablation settings reported in \cref{tab:ablation} on a subset of TransLayers-Vid Short.

\noindent\textbf{Training objectives.}
Adding SCL supervision reduces both depth errors (\cref{tab:ablation}a), with the full objective achieving the best overall performance. Pixel reconstruction provides local depth supervision that complements the cross-view constraints between observations of the same surface.

\noindent\textbf{Layer-conditioned prediction.}
We compare a single query with four-query variants using shared LoRA, independent LoRA, and S2S-DiT (\cref{tab:ablation}b). S2S-DiT has the lowest REL and RMSE among the tested variants; the single-query variant has the highest depth errors. Due to space constraints, further loss ablations and memory implementation details will be provided in the supplementary material.

\noindent\textbf{Event supervision.}
Count supervision substantially improves event validity (\cref{tab:ablation}c). The full supervision configuration further improves count accuracy and IoU at all three evaluated surface ranks.

\section{Conclusion}
We define Video Layered Depth Recovery, build TransLayers-Vid with synchronized multilayer supervision, and develop TransLayers to recover transparent-scene geometry from video. Using video context and layered prediction, TransLayers recovers transparent interfaces and the geometry beyond them. TransLayers advances the state of the art in multilayer depth estimation and supports a more complete understanding of transparent scenes.

\label{arr:main-text-end}
\FloatBarrier
\phantomsection\label{sec:references}
{\small\bibliographystyle{ieeenat_fullname}\bibliography{references}}
\end{document}